\documentclass[11pt]{article}

\usepackage[preprint]{acl}

\usepackage{times}
\usepackage{latexsym}
\usepackage[T1]{fontenc}
\usepackage[utf8]{inputenc}
\usepackage{microtype}
\usepackage{inconsolata}
\usepackage{graphicx}

\usepackage{booktabs}
\usepackage{amsmath}
\usepackage{amssymb}
\usepackage{amsfonts}
\usepackage{multirow}
\usepackage{xcolor}


\title{Towards Generalizable Medical Vision-Language Models for Pathology
Classification via Reinforcement Learning}

\author{%
  Ahmet Salih Yaman$^{1,2}$ \quad
  Ya\c{s}ar Utku Al\c{c}alar$^{1}$ \quad
  Yingxue Zhou$^{3}$ \quad
  Mehmet Ak\c{c}akaya$^{1}$ \\
  $^{1}$University of Minnesota \quad
  $^{2}$Marmara University \quad
  $^{3}$Apple
}

\begin{document}
\maketitle

\begin{abstract}
Vision-language models (VLMs) have demonstrated strong visual reasoning capabilities and are increasingly adopted for medical imaging, including MRI. However, pathology recognition with medical VLMs is commonly trained and evaluated using multiple-choice questions (MCQs), leaving their generalization beyond predefined answer choices unclear. On a fastMRI+ derived knee and brain MRI benchmark, we show that an MCQ-trained VLM achieves 96\% accuracy in the standard MCQ setting, but performance drops to 57\% when answer choices are shuffled and falls below 7\% when the model must identify the pathology from the full curated vocabulary, revealing limited generalization beyond the MCQ setting. To address this limitation, we propose a two-stage training framework over the full pathology vocabulary. We first perform parameter-efficient supervised fine-tuning, followed by Group Relative Policy Optimization (GRPO) to further improve generalization, yielding substantial gains in full-vocabulary (FV) accuracy and robustness to answer-option order. We further extend the framework with Rank-DDx, which generates a ranked top-3 differential using rank-wise credit assignment and substantially improves top-3 recall while preserving top-1 accuracy. Our results highlight the importance of moving beyond MCQ-based training toward more generalizable and clinically meaningful pathology recognition with medical VLMs. Code will be released.

\end{abstract}

\section{Introduction}

Vision-language models (VLMs) have emerged as powerful tools for multimodal reasoning across clinical imaging domains \citep{li2023llavamed,lau2018vqarad,liu2021slake}, and have been developed most extensively for chest X-ray and CT \citep{sellergren2025medgemma}. 
MRI is harder to adopt, as the intensities are in arbitrary units, with no standard quantitative scale \citep{nyul1999standardizing}, and there are multiple different imaging contrasts with which the same anatomy can be imaged. 
In recent spatially grounded MRI benchmarks \citep{sgmri2025}, diagnostic classification commonly relies on closed-world multiple-choice questions (MCQs), alongside binary yes/no verification. While such closed-world benchmarks offer straightforward automated evaluation, they risk inducing shortcut learning, in which models can exploit option positions, distractor heuristics, and language priors rather than performing multimodal reasoning grounded in the imaging evidence \citep{geirhos2020shortcut,zheng2024mcqselectors,pezeshkpour2024order}. 
Beyond the MCQ setup, several works have considered report generation, including AutoRG-Brain \citep{lei2024autorgbrain} and OmniMRI \citep{he2025omnimri}, which produce free text. However, this needs its own evaluation machinery. 

\begin{figure*}[t]
\centering
\includegraphics[width=\textwidth]{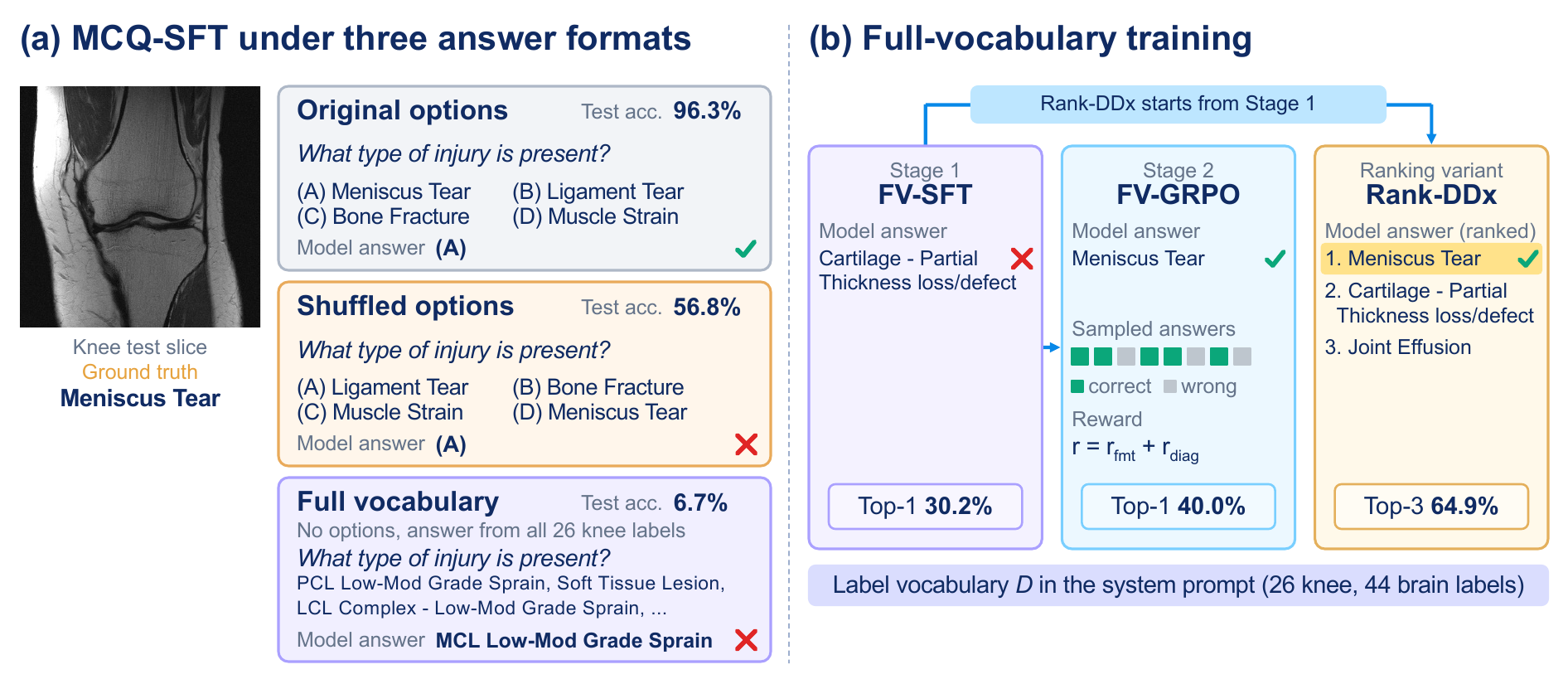}
\caption{\textbf{Overview.} (a)~MCQ-SFT on one knee test slice under three answer formats, with accuracies over the full test set. The MCQ-trained model answers (A) in both option orders, although shuffling moves the correct answer to (D), and fails when it must name the finding from the full vocabulary. Since (A) is the correct option for 88.7\% of the test questions in the curated MCQ training database, answering (A) regardless of the image already scores 88.7\%, and MCQ-SFT keeps 95.5\% when the MR image is replaced by a black square with no image content. (b)~The proposed full-vocabulary training, with each model's output for the same slice. GRPO corrects the answer of FV-SFT and raises top-1 accuracy from 30.2\% to 40.0\%, and Rank-DDx places the correct finding first in its top-3 differential. The image-independent canonical output, which always gives the most frequent training labels, reaches 25.0\% top-1 and 50.0\% top-3. %
}
\label{fig:teaser}
\end{figure*}

The issues related to MCQs are further exacerbated when medical VLMs trained on closed-world MCQs are evaluated outside the MCQ format, where their apparent competence degrades sharply. On a benchmark derived from expert fastMRI+ annotations \citep{zbontar2018fastmri,zhao2022fastmriplus}, a fine-tuned VLM achieves 96\% accuracy on the original MCQ orderings, but its accuracy falls to 57\% under a simple permutation of the options and to 7\% when it must name the finding from the full pathology vocabulary (Figure~\ref{fig:teaser}a).

To address the generalization issues and the limitations of the MCQ setup, we study a two-stage training framework in a clinically realistic full-vocabulary (FV) setting, where the model chooses among the 26 knee or 44 brain pathology entities of a curated dictionary.  This places our work in a setting between the MCQ and free text production, where no options are shown, but the answer must come from a curated vocabulary, which keeps the reward deterministic. In the first stage, we perform parameter-efficient supervised fine-tuning (SFT) with low-rank adaptation (LoRA) \citep{hu2022lora} directly over the full vocabulary, moving the model from option-letter selection to naming a pathology entity. In the second stage, we apply group relative policy optimization (GRPO) \citep{shao2024deepseekmath} with a composite reward that combines a format term with a diagnostic term based on exact match for single findings and Jaccard set alignment for multi-pathology cases. Finally, we extend the policy from a single answer to a ranked top-3 differential, adapting rank-level credit assignment \citep{zhu2025rankgrpo} to MRI diagnosis (Rank-DDx), and add a variant that reasons before ranking and repairs uninformative rollout groups by rank swapping (Rank-Swap). Figure~\ref{fig:teaser}b summarizes the pipeline.

\paragraph{Contributions.}
(i) %
We analyze the generalization limits of MCQ-trained medical VLMs on knee and brain MRI against both an image-independent canonical output, which always gives the most frequent training answer, and a black-image control input, and show that MCQ accuracy largely reflects option-order shortcuts and textual cues rather than the image. 
(ii) We present a two-stage method, full-vocabulary SFT followed by GRPO, that raises full-vocabulary accuracy from 30.23\% to 40.01\% and reduces sensitivity to option permutation from $-39.47$ points to between $+1.95$ and $+4.67$ points.
(iii) We introduce two ranked-differential variants, Rank-DDx and Rank-Swap, which raise top-3 recall well above an image-independent canonical output list while keeping top-1 accuracy close to that of the single-answer policy.

\section{Related Work}

\paragraph{Medical VLMs and MRI.}
Multimodal foundation models have been increasingly adapted for clinical decision support \citep{li2023llavamed,lau2018vqarad,liu2021slake}, and recent surveys chart this move from task-specific models toward foundation models for medical image interpretation \citep{jiao2026foundation}. Generalist medical VLMs extend open foundation models using large medical training datasets. For instance, MedGemma adapts Gemma~3 \citep{sellergren2025medgemma}, and Lingshu builds on Qwen2.5-VL \citep{xu2025lingshu}, and both report gains on medical multimodal question answering. For MRI, the fastMRI initiative \citep{zbontar2018fastmri} and the fastMRI+ pathology annotations \citep{zhao2022fastmriplus} provide knee and brain studies with expert labels, and the SGMRI-VQA benchmark adds spatially grounded reasoning over annotated slices \citep{sgmri2025}. Nonetheless, diagnostic classification in these benchmarks is still commonly evaluated in closed form, with multiple-choice or yes/no questions. We also note that a separate line of work generates free-text findings and reports. AutoRG-Brain produces brain MRI reports grounded in pixel-level anatomical and lesion segmentations \citep{lei2024autorgbrain}, and OmniMRI trains a single vision-language foundation model across reconstruction, segmentation, detection, diagnosis, and report generation \citep{he2025omnimri}. However, free text requires its own evaluation machinery, which includes label extraction with negation handling \citep{peng2018negbio,smit2020chexbert}, entity-relation matching \citep{jain2021radgraph}, and LLM-based judges \citep{zheng2023judging,ostmeier2024green}. As aforementioned, our setting sits between closed-form questions and free text, where we restrict the answer to a canonical vocabulary. This approach removes the option list, while allowing a deterministic, auditable reward during RL and a strict set-equality metric at test time, at the cost of open-world coverage.

\paragraph{Evaluation biases and shortcut learning.}
Deep networks are prone to shortcut learning, relying on spurious statistical correlations rather than learning the underlying causal mechanism \citep{geirhos2020shortcut}. In particular, language models show pronounced sensitivity to option positions, token length, and distractor patterns in multiple-choice settings \citep{zheng2024mcqselectors,pezeshkpour2024order}. In clinical imaging, where decision reliability is paramount, such evaluation artifacts may lead to an overestimation of the model's capabilities.

\paragraph{Reinforcement learning for reasoning.}
Reinforcement learning from task feedback has substantially advanced reasoning in foundation models \citep{schulman2017ppo,shao2024deepseekmath}. GRPO removes the separate value network by computing relative advantages across sampled rollout groups \citep{shao2024deepseekmath,liu2025drgrpo}, and sequence-level importance sampling improves training stability \citep{zheng2025gspo}. In the medical domain, GRPO has been applied to MCQ-style medical visual question answering (VQA) \citep{pan2025medvlmr1,lai2025medr1}. For ranked outputs, Rank-GRPO treats each rank of a recommendation list as its own action, with rank-wise advantages and item-level importance ratios \citep{zhu2025rankgrpo}. LUFFY augments GRPO groups with off-policy reasoning traces to supplement the weaker signal in the on-policy samples
\citep{yan2025luffy}. Our rank swap is a narrower relative of this idea that only reorders the model's own list.

\section{Methodology}

\paragraph{Problem formulation and pathology space.}
Let $\mathbf{X}$ denote an input MRI slice and $\mathbf{q}$ a clinical query about the pathology present. The correct options of the benchmark originate from the fastMRI+ expert annotations \citep{zhao2022fastmriplus}. For knee, the same finding is written in several ways, differing in case, punctuation, wording (e.g., \emph{meniscal tear} vs.\ \emph{meniscus tear}), or level of detail (e.g., \emph{lateral meniscus tear}). Brain options are already consistent. We consolidate them into a curated canonical dictionary $\mathcal{D}$ of 26 knee and 44 brain entities that occur as a gold answer at least once in the training split, including the explicit negative entities \emph{No injury} (knee) and \emph{None} (brain). No test label enters its construction. The model is shown $\mathcal{D}$ for the query's anatomy and must answer with entries of $\mathcal{D}$. The dictionary is presented in a fixed order in which no label with 100 or more training gold occurrences is placed among the first or last five entries, so that list position cannot stand in for frequency (Appendix~\ref{app:vocab}).

\subsection{Single-Answer Training}
\label{sec:single}

\paragraph{Stage 1: full-vocabulary supervised fine-tuning (FV-SFT).}
In standard MCQ fine-tuning, the prompt lists four candidate options (A) through (D) and the target is the correct option letter. Our Stage~1 SFT removes the candidate options from the user turn and places $\mathcal{D}$ in the system prompt. The target is a JSON object $\mathbf{y} = \{\texttt{``reasoning''}: \dots,\ \texttt{``answer''}: \dots\}$ that contains a short clinical rationale and the predicted entity (Appendix~\ref{app:prompts}). We adapt the language model with LoRA \citep{hu2022lora} on its attention and feed-forward projections, keep the vision encoder frozen, and optimize the standard cross-entropy loss.

\paragraph{Stage 2: full-vocabulary GRPO (FV-GRPO).}
Initialized from the Stage~1 checkpoint, the policy $\pi_\theta$ samples a group of $G$ completions $\{o_1,\dots,o_G\} \sim \pi_{\theta_{\mathrm{old}}}$ for each $(\mathbf{X}, \mathbf{q})$ and optimizes the clipped surrogate \begin{equation}
\mathcal{L}(\theta) = -\frac{1}{G\,T}\sum_{i=1}^{G}\sum_{t=1}^{|o_i|}\Big[\ell_i(\theta)
- \beta\,\mathbb{D}_{\mathrm{KL}}^{(i,t)}\Big],
\end{equation}
with
$\ell_i(\theta) = \min\big(\rho_i A_i,\,
\mathrm{clip}(\rho_i, 1{-}\epsilon, 1{+}\epsilon)A_i\big)$,
where
$\rho_i = \big(\pi_\theta(o_i \mid \mathbf{q}, \mathbf{X}) /
\pi_{\theta_{\mathrm{old}}}(o_i \mid \mathbf{q}, \mathbf{X})\big)^{1/|o_i|}$ is the length-normalized sequence-level importance ratio \citep{zheng2025gspo}, $A_i = (r(o_i) - \bar{r})/(\sigma_r + \epsilon_{\mathrm{std}})$ is the advantage normalized by the group mean $\bar{r}$ and standard deviation $\sigma_r$ of the rewards, $\mathbb{D}_{\mathrm{KL}}^{(i,t)}$ is the per-token estimate of $\mathbb{D}_{\mathrm{KL}}(\pi_\theta \,\|\, \pi_{\mathrm{ref}})$ of \citet{shao2024deepseekmath}, and the constant $T$ is the maximum completion length.

When all $G$ rollouts receive the same reward, $\sigma_r = 0$ and every advantage vanishes, so the group contributes no policy gradient. In the four-option setting this happens from the start of training (Figure~\ref{fig:dynamics}, Table~\ref{tab:dynamics}), where with $G=4$, 93\% of the MCQ-GRPO groups in the
first 250 steps have zero reward variance. This is because the policy already answers
almost every question with the same letter. Expanding the decision space from four options to $|\mathcal{D}|$ entities gives rollouts more distinct answers to disagree on. With the same $G=4$, FV-GRPO starts at 55\%, and $G=8$ lowers this to 34\%. It does not, however, guarantee $\sigma_r > 0$. As the policy converges, its answers concentrate again, and the fraction rises to 80--82\% in the last 250 steps for both group sizes. The larger vocabulary therefore delays groups with zero reward variance but does not prevent them.

\paragraph{Composite reward and answer resolution.}
The reward $r(o_i) = r_{\mathrm{fmt}}(o_i) + r_{\mathrm{diag}}(o_i)$ combines structural compliance with diagnostic accuracy. The format reward $r_{\mathrm{fmt}}(\cdot)$ awards $+0.15$ each for a non-empty reasoning field and a non-empty answer field in valid JSON, and applies $-1.0$ to degenerate outputs in which line breaks or a known repetition artifact make up at least half of the characters. The diagnostic reward $r_{\mathrm{diag}}(\cdot)$ maps the answer field to $\mathcal{D}$ and compares the resulting set of predicted entities $\hat{\mathcal{Y}}$ with the gold set $\mathcal{Y}^{*}$. Most queries have a single gold entity $y^{*}$, and the reward is all-or-nothing, while a few carry several gold entities (64 of the 1{,}482 scored test queries). For the latter, matching the full gold set is rare (FV-SFT does so for 3 of the 64), so an all-or-nothing reward would leave most rollout groups without signal. We therefore give partial credit by the Jaccard overlap and add a bonus for an exact match,
\begin{equation}
r_{\mathrm{diag}} =
\begin{cases}
2.0 \cdot \mathbb{I}[\hat{y} = y^{*}] & \text{single},\\[2pt]
1.5\,J + 0.5\,\mathbb{I}[\hat{\mathcal{Y}} = \mathcal{Y}^{*}] & \text{multi},
\end{cases}
\end{equation}
where
$J = |\hat{\mathcal{Y}} \cap \mathcal{Y}^{*}| / |\hat{\mathcal{Y}} \cup \mathcal{Y}^{*}|$
is the number of shared entities divided by the number of entities in either set. The bonus ensures that an exact match always scores the highest, while giving both branches a ceiling of 2.0. For example, for the gold set \{\emph{Edema}, \emph{Mass}\}, the answers \{\emph{Edema}, \emph{Mass}\}, \{\emph{Edema}, \emph{Mass}, \emph{Hemorrhage}\}, and \{\emph{Edema}\} receive $1.5 \cdot 1 + 0.5 = 2.0$, $1.5 \cdot \tfrac{2}{3} = 1.0$, and $1.5 \cdot \tfrac{1}{2} = 0.75$. At test time, only an exact set match counts (Section~\ref{sec:setup}). To ensure the answer resolution is deterministic, evaluation is confined to the JSON \texttt{answer} field. Under this protocol, absence of pathology is expressed using canonical null entities, casing and punctuation are standardized, and a manually curated dictionary of 57 knee-related strings harmonizes the remaining benchmark targets with $\mathcal{D}$ (Appendix~\ref{app:audit}). 

\subsection{Ranked-Differential Training}
\label{sec:ranking}

A single answer per slice hides how much probability the model places on competing findings, whereas a clinical reader usually commits to a short differential rather than a single label. Furthermore, we have found that in practice, the single-answer policy also concentrates on a few frequent labels (Section~\ref{sec:per_anatomy}). We therefore train a second policy, initialized from Stage~1 and trained on the same data, to output a ranked differential of $K=3$ entities from $\mathcal{D}$.

\paragraph{Rank-DDx.}
The completion is a numbered list $\hat{y}_1, \hat{y}_2, \hat{y}_3$. Following Rank-GRPO \citep{zhu2025rankgrpo}, the $G$ rollouts of a slice form a $G \times 3$ table of hits, one row per rollout and one column per list position. Unlike Section~\ref{sec:single}, where each rollout receives one reward, each list line is rewarded separately and compared only with the same line of the other rollouts, so a correct entry at rank~2 is reinforced even when rank~1 is wrong. The rank-level reward is binary, 
\begin{equation}
r_k = \mathbb{I}\big[\hat{y}_k \in \mathcal{Y}^{*} \wedge \hat{y}_k \notin \{\hat{y}_1, \dots, \hat{y}_{k-1}\}\big].
\end{equation}
Thus, a gold label is credited once and repeating a correct name earns nothing. Advantages are normalized per rank column across the group, $A_{i,k} = (r_{i,k} - \bar{r}_{\cdot,k}) / (\sigma_{\cdot,k} + \epsilon_{\mathrm{std}})$, and assigned to the tokens of list line $k$. The importance ratio of item $k$ is the geometric mean of its per-token ratios \citep{zhu2025rankgrpo}. Following Rank-GRPO, list length is shaped at the token level. In particular, the end-of-sequence (EOS) token receives a $+0.1$ reward if the list contains exactly three items and a $-0.1$ penalty if it contains fewer, while all tokens generated beyond the third item incur a step penalty of $-0.1$
(Appendix~\ref{app:ranking}).

\paragraph{Rank-Swap.}
As an alternative, we also consider a model that generates a concise one- or two-sentence reasoning rationale prior to the ranked list, while all other settings follow Rank-DDx. 
Reasoning tokens receive the rank-1 advantage $A_{i,1}$, since the first-ranked entity is the model's primary answer and the reasoning is written to support it. Rank swapping is designed for a key failure mode we have observed in Rank-DDx, where no rollout places a gold entity at rank 1 despite some rollouts having near-misses at rank~2 or~3.
In such a group, the rank-1 column is constant and gives no gradient. For each such group we copy the near-miss rollout with the best-ranked gold entity, move that line to rank~1, and put the copy in place of a rollout that earned nothing at any rank (or, if none exists, in place of its source). The copy's reasoning tokens are masked from the loss calculation, since the reasoning was originally generated for a different candidate ordering. %
The swap uses training labels only. %
Therefore the swapped copy is not sampled from the current policy, introducing a controlled off-policy component during optimization. 

\section{Experimental Setup}
\label{sec:setup}

\paragraph{Data and splits.}
We use the slice-level classification questions of the SGMRI-VQA benchmark \citep{sgmri2025}, which is built on fastMRI knee and brain studies \citep{zbontar2018fastmri} with fastMRI+ annotations \citep{zhao2022fastmriplus}. Questions, answer options, answer keys, and the train/test split are used as released, without modification. Slice images are rendered from the fastMRI reconstructions at the slice indices of the benchmark. The training split contains 4{,}940 questions, 2{,}499 knee questions from 747 volumes and 2{,}441 brain questions from 427 volumes. The gold entities of a full-vocabulary query are the correct option(s) of the corresponding MCQ mapped onto $\mathcal{D}$. The three training questions whose correct option has no entry in $\mathcal{D}$ are dropped by FV-SFT and FV-GRPO (4{,}937 questions), and one is dropped by the ranking variants (4{,}939). The test split contains 1{,}492 questions from 292 volumes (149 knee, 143 brain) and covers 16 of the 26 knee and 26 of the 44 brain entities. Splits are volume-disjoint, with no volume shared between training and test. Ten test questions (7 knee, 3 brain) have a correct option outside $\mathcal{D}$ and are excluded from full-vocabulary scoring, leaving 1{,}482 scored queries (743 knee, 739 brain), of which 64 carry multiple gold labels (58 brain, 6 knee).

\paragraph{Models.}
All trained models use Qwen3-VL 8B \citep{qwen3vl2025} with LoRA \citep{hu2022lora}. We compare (0)~the zero-shot \textbf{Base} model without any adapter; (1)~\textbf{MCQ-SFT}, standard SFT on the four-option MCQ format; (2)~\textbf{MCQ-GRPO}, GRPO on the MCQ format ($G=4$) initialized from MCQ-SFT, trained either with the original option order or with options randomly permuted in every training question (\textbf{MCQ-GRPO, shuffled}); (3)~\textbf{FV-SFT} (Stage~1); (4)~\textbf{FV-GRPO} with $G=4$ and $G=8$ (Stage~2); (5)~\textbf{Rank-DDx} (binary reward, $G=8$); and (6)~\textbf{Rank-Swap}, Rank-DDx with a reasoning paragraph and rank swapping ($G=8$). FV-GRPO, Rank-DDx, and Rank-Swap are initialized from FV-SFT. Hyperparameters are in Appendix~\ref{app:hparams}. For reference, we also evaluate two generalist medical VLMs zero-shot, trained on multiple imaging modalities rather than MRI alone, Lingshu-7B \citep{xu2025lingshu} and the instruction-tuned MedGemma-4B
\citep{sellergren2025medgemma}, with the same prompts, dictionary order, decoding budget (384 new tokens, or 256 for ranked lists), and scorer. They are served with vLLM. With this setup, the Base model reproduces its values in Table~\ref{tab:main_results} within 0.21 points on MCQ and 0.81 points on FV top-1.

\paragraph{Metrics.}
\emph{MCQ (Orig.)} and \emph{MCQ (Shuf.)} measure accuracy on the 1{,}434 single-answer MCQ questions in their original option order and under a fixed random permutation (seed 42) of the options, and $\Delta$ is Shuf.\ minus Orig. \emph{Full-vocabulary top-1} (FV top-1) counts a query as correct only if the set of predicted entities equals the gold set. All models, including the ranking variants, are scored with the same single-answer full-vocabulary prompt for this metric. \emph{Top-3 recall} counts a query as correct if any gold entity appears among the first three ranked entities. The two ranking variants are evaluated with the prompt they were trained on. All other models were not trained to rank, so they share one common protocol, using the reasoning-plus-list prompt of Appendix~\ref{app:prompts} with the same fixed dictionary order. 
Because accuracy can be inflated by label priors, every metric is reported next to an image-independent canonical output derived from the training split. For MCQ, this is the most frequent answer letter of the original (unshuffled) training split, (A), which serves as the same reference for all models, including MCQ-GRPO trained with shuffled options. For FV top-1, it is the most frequent training entity per anatomy (knee \emph{Meniscus Tear}, brain \emph{Craniotomy}), and for top-3 recall, the three most frequent training entities per anatomy.
An answer is read from the JSON \texttt{answer} field. A reply that consists only of an option letter or only of a dictionary entry is taken as that answer, and letters or entities that appear elsewhere in the reasoning are never read. Outputs truncated before the answer count as wrong.

\section{Results}

\begin{table*}[t]
\centering
\small
\setlength{\tabcolsep}{5pt}
\begin{tabular}{lcccccc}
\toprule
\textbf{Model} & \textbf{RL} & \textbf{MCQ (Orig.)} & \textbf{MCQ (Shuf.)} & \textbf{MCQ $\Delta$} & \textbf{FV top-1} & \textbf{Top-3 recall} \\
\midrule
Image-indep.\ output (training prior) & -- & 88.70 & 24.27 & $-64.44$ & 25.03 & 50.00 \\
\midrule
Base (zero-shot) & None & 43.58 & 43.93 & $+0.35$ & \phantom{0}8.16 & 23.35 \\
Lingshu-7B (zero-shot) & None & 41.07 & 46.30 & $+5.23$ & 20.85 & 12.96\\
MedGemma-4B (zero-shot) & None & 57.81 & 59.27 & $+1.46$ & 11.13 & 20.45\\
\midrule
MCQ-SFT (baseline) & None & 96.30 & 56.83 & $-39.47$ & \phantom{0}6.68 & 28.34\\
MCQ-GRPO & MCQ & 96.44 & 49.93 & $-46.51$ & \phantom{0}6.82 & 20.78 \\
MCQ-GRPO, shuffled & MCQ & 88.98 & 83.26$^{\S}$ & $-5.72$ & 21.32 & 37.25\\
\midrule
FV-SFT (Stage 1) & None & 50.14 & 54.81 & $+4.67$ & 30.23 & 46.83\\
FV-GRPO ($G{=}4$) & FV & 53.00 & 55.30 & $+2.30$ & 39.27 & 51.08\\
FV-GRPO ($G{=}8$) & FV & 54.11 & 56.07 & $+1.95$ & \textbf{40.01} & 53.64\\
\midrule
Rank-DDx & Rank & 55.23 & 58.02 & $+2.79$ & 38.80 & \textbf{64.91} \\
Rank-Swap & Rank & 56.62 & 58.93 & $+2.30$ & 39.34 & 61.13 \\
\bottomrule
\end{tabular}
\caption{\textbf{Diagnostic performance on fastMRI+} (accuracy in \%, all
trained models use Qwen3-VL 8B). MCQ columns use the 1{,}434 single-answer MCQ questions, whereas FV top-1 and
top-3 use the 1{,}482 full-vocabulary queries. $\Delta$ = Shuf.\ $-$ Orig.
In the RL column, MCQ denotes GRPO on the MCQ format (initialized from MCQ-SFT), FV denotes
single-answer full-vocabulary GRPO, and Rank denotes ranked-list GRPO (both initialized
from FV-SFT). The image-independent canonical output is the most
frequent training answer letter (MCQ), the most frequent training entity per
anatomy (FV top-1), or the three most frequent training entities per anatomy
(top-3). Every model is evaluated on every task, including
tasks it was not trained for. Top-3 recall uses each ranking model's own
prompt and the common protocol of Section~4 for all other models.
$^{\S}$Robust to shuffling only in appearance. With a black image instead of
the MRI, this model still reaches 84.38\% on the original order (76.85\% when
also shuffled), so it answers from cues other than the image
(Appendix~\ref{app:blank}).}
\label{tab:main_results}
\end{table*}

\begin{table*}[t]
\centering
\small
\setlength{\tabcolsep}{4.5pt}
\begin{tabular}{lcccccccc}
\toprule
& \multicolumn{4}{c}{\textbf{Knee}} & \multicolumn{4}{c}{\textbf{Brain}} \\
\cmidrule(lr){2-5}\cmidrule(lr){6-9}
\textbf{Model} & \textbf{MCQ (O)} & \textbf{MCQ (S)} & \textbf{FV top-1} & \textbf{Top-3} & \textbf{MCQ (O)} & \textbf{MCQ (S)} & \textbf{FV top-1} & \textbf{Top-3} \\
\midrule
Image-indep.\ output & 86.13 & 25.87 & 34.19 & 56.26 & 91.52 & 22.51 & 15.83 & 43.71 \\
\midrule
Base (zero-shot) & 43.60 & 41.60 & \phantom{0}9.56 & 19.25 & 43.57 & 46.49 & \phantom{0}6.77 & 27.47 \\
Lingshu-7B (zero-shot) & 32.53 & 33.73 & 28.26 & 14.13& 50.44 & 60.09 & 13.40 & 11.77\\
MedGemma-4B (zero-shot) & 58.13 & 55.87 & \phantom{0}8.48 & 13.86& 57.46 & 63.01 & 13.80 & 27.06\\
\midrule
MCQ-SFT (baseline) & 95.33 & 64.80 & \phantom{0}4.04 & 33.78& 97.37 & 48.10 & \phantom{0}9.34 & 22.87\\
MCQ-GRPO & 95.60 & 56.67 & \phantom{0}5.52 & 17.50& 97.37 & 42.54 & \phantom{0}8.12 & 24.09 \\
MCQ-GRPO, shuffled & 91.87 & 87.47 & 31.22 & 43.47& 85.82 & 78.65 & 11.37 & 30.99\\
FV-SFT (Stage 1) & 51.73 & 54.27 & 32.03 & 50.07& 48.39 & 55.41 & 28.42 & 43.57\\
FV-GRPO ($G{=}4$) & 48.67 & 48.00 & 45.22 & 53.43& 57.75 & 63.30 & 33.29 & 48.71\\
FV-GRPO ($G{=}8$) & 47.20 & 46.93 & 45.49 & 50.34& 61.70 & 66.08 & \textbf{34.51} & 56.97\\
Rank-DDx & 56.00 & 55.73 & \textbf{45.90} & \textbf{69.58} & 54.39 & 60.53 & 31.66 & 60.22 \\
Rank-Swap & 51.87 & 50.67 & 45.63 & 60.97 & 61.84 & 67.98 & 33.02 & \textbf{61.30} \\
\bottomrule
\end{tabular}
\caption{\textbf{Per-anatomy results} (accuracy in \%). MCQ uses 750 knee and 684
brain single-answer questions, whereas FV top-1 and top-3 use 743 knee and 739 brain
scored queries. (O) and (S) denote the original and shuffled option order. The image-independent canonical output is defined as in
Table~\ref{tab:main_results}.}
\label{tab:per_anatomy}
\end{table*}

\subsection{Closed-World MCQ Models Do Not Transfer}

As shown in Table~\ref{tab:main_results}, the MCQ-SFT baseline reaches 96.30\% on the original MCQ test set. Permuting the option order, without changing the image or the question, lowers accuracy by 39.47 points to 56.83\%. On the full-vocabulary task the same model reaches 6.68\%, far below the 25.03\% obtained by always answering the most frequent label of each anatomy. As shown in Table~\ref{tab:per_anatomy}, the collapse is not specific to one anatomy. The permutation drop is 30.53 points on knee and 49.27 points on brain, and full-vocabulary accuracy is 4.04\% and 9.34\%. The zero-shot base model shows that this shortcut is acquired during MCQ training, since it reaches only 43.58\% on the original order and is unaffected by shuffling ($+0.35$ points), and its full-vocabulary accuracy (8.16\%) is higher than that of the MCQ-trained model.

\begin{figure}[t]
\centering
\includegraphics[width=\columnwidth]{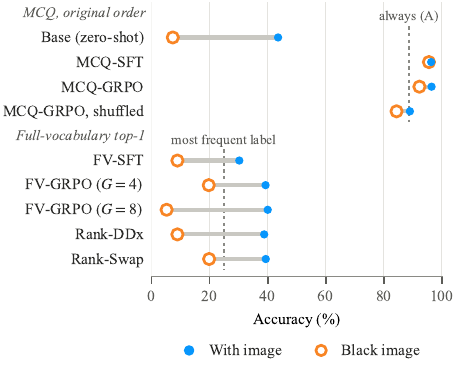}
\caption{Accuracy with the real image (filled) and with a black image (ring).
Each model is scored on the task it was trained for, with the Base and MCQ models
on single-answer MCQs in the original order and the full-vocabulary models on top-1.
Dashed lines show the image-independent canonical output (always (A) at 88.70\%, and the most frequent entity per
anatomy at 25.03\%).}
\label{fig:blank}
\end{figure}

The shortcut is available because the answer key of the benchmark is heavily skewed, as (A) is among the correct options for 85.0\% of the knee and 93.0\% of the brain training questions and is the correct option for 88.7\% of the single-answer test questions. An image-independent canonical output of (A) therefore reaches 88.70\% on the original order, and MCQ-SFT exceeds it by only 7.6 points. With the image replaced by a black square, MCQ-SFT still reaches 95.54\% (Figure~\ref{fig:blank}), far above the 25\% chance level expected without visual information (Appendix~\ref{app:blank}). Applying GRPO to the MCQ format does not remove the shortcut. MCQ-GRPO reaches 96.44\% on the original order, 92.26\% with a black image, and loses 46.51 points under shuffling. Permuting the options during training appears to fix the problem, since accuracy under shuffling rises to 83.26\%, but the model has not learned to use the image, since it still reaches 84.38\% with a black image (76.85\% with a black image and shuffled options), and on the full-vocabulary task it falls to 21.32\%, below the image-independent canonical output. The shortcut is acquired through MCQ training rather than inherent to every model. In fact, with a black image, the Base model falls from 43.58\% to 7.32\% and declines to choose an option for 81\% of the questions, and FV-GRPO drops from 54.11\% to 32.01\%. MCQ accuracy in this benchmark therefore mostly reflects option-order shortcuts and textual cues in the options rather than visual diagnosis, and balancing the answer key alone does not remove them.

\subsection{Zero-Shot Medical VLMs}

Neither of the two medical VLMs exploits the option-order shortcut (Table~\ref{tab:main_results}). Their accuracy under shuffled options is above their accuracy in the original order ($\Delta$ of $+5.23$ for Lingshu-7B and $+1.46$ for MedGemma-4B). On the full-vocabulary task, however, both remain below the image-independent canonical output (20.85\% and 11.13\% vs.\ 25.03\%), and so does their top-3 recall (12.96\% and 20.45\% vs.\ 50.00\%).

\subsection{Full-Vocabulary SFT and GRPO}

Full-vocabulary SFT (Stage~1) reaches 30.23\% top-1. On MCQs its accuracy is lower than the MCQ baseline's in the original order but changes by only $+4.67$ points under shuffling, and the GRPO models change by $+2.30$ and $+1.95$ points. These models are thus much less sensitive to option order than the MCQ baseline, although not invariant to it. GRPO raises full-vocabulary top-1 to 39.27\% ($G=4$) and 40.01\% ($G=8$), a gain of 9.8 points from Stage~1 to Stage~2 ($G=8$). The difference between $G=8$ and $G=4$ is only 0.74 points, so we do not claim a benefit of the larger group. Unlike the MCQ models, the full-vocabulary models depend on the image. With a black image, each of them gives the same entity for almost every query of an anatomy and falls to 5.2--19.8\%, below the image-independent canonical output  (Figure~\ref{fig:blank}, Appendix~\ref{app:blank}).

\subsection{Per-Anatomy Analysis}
\label{sec:per_anatomy}

The gains are uneven across anatomies (Table~\ref{tab:per_anatomy}). On knee, FV-GRPO ($G=8$) reaches 45.49\% against 32.03\% after SFT and 34.19\% for the image-independent canonical output (\emph{Meniscus Tear}), an 11.3-point margin over this baseline. On brain, it reaches 34.51\% against 28.42\% after SFT, and 15.83\% for the canonical output (\emph{Craniotomy}). On knee, all fine-tuned models concentrate their predictions on four to six of the 16 entities present in the test set (six after FV-SFT, four after FV-GRPO), which is dominated by \emph{Meniscus Tear} (about one third of the queries). GRPO does not narrow the predictions further in terms of class-balanced performance, as macro-averaged recall rises from 15.1\% to 16.3\% on knee and from 11.4\% to 12.9\% on brain, against 6.3\% and 3.8\% for this baseline. Rare knee entities nevertheless remain unpredicted. This is a limitation that RL does not remove over a fixed SFT initialization, because RL cannot reinforce answers that its rollouts never produce. Per-class results are given in Appendix~\ref{app:perclass}.

\subsection{Ranked Differentials}

Rank-DDx and Rank-Swap reach full-vocabulary top-1 accuracies of 38.80\% and 39.34\%, within 1.2 points of FV-GRPO ($G=8$) at 40.01\%. Scored on their native ranked output, rank-1 accuracy is 38.46\% and 39.27\%. Their benefit lies in the differential, where top-3 recall is 64.91\% for Rank-DDx and 61.13\% for Rank-Swap, against 53.64\% for the best model not trained to rank (FV-GRPO, $G=8$) and 50.00\% for the image-independent canonical output. The comparison with the canonical output matters, because when merely prompted for a list, the MCQ-trained models (20.78--37.25\%) and FV-SFT (46.83\%) fall below this image-independent baseline, and the FV-GRPO models barely exceed it. On knee, this list of the three most frequent labels reaches 56.26\%, more than any model not trained to rank, whereas Rank-DDx reaches 69.58\%. On brain, the canonical output is weaker (43.71\%), and Rank-Swap is best at 61.30\%. The ranked lists also recover rare entities. Averaged over knee classes, the gold entity appears in the Rank-DDx list for 34.9\% of the queries of a class, against 23.9\% for the prompted FV-GRPO list and 18.8\% for the image-independent canonical output (Appendix~\ref{app:perclass}). The gain is not an artifact of the prompt, since FV-GRPO ($G=8$) reaches 50.40\% top-3 recall when evaluated with the Rank-DDx prompt instead, so we report the higher of its two values.

Among the models trained on the full vocabulary, the two ranking variants have the highest shuffled MCQ accuracies (58.02\% and 58.93\%), slightly above MCQ-SFT (56.83\%), although the differences among these models are small. Rank swapping addresses the stall of the rank-1 column during training (Figure~\ref{fig:dynamics}), but at test time the Rank-Swap policy still concentrates rank~1 on frequent labels, and its top-3 recall is below that of Rank-DDx. Since we did not train a variant with the reasoning paragraph but without swapping, the separate contributions of the reasoning paragraph and of the swap cannot be isolated.

\section{Discussion}

\begin{figure}[!h]
\centering
\includegraphics[width=\columnwidth]{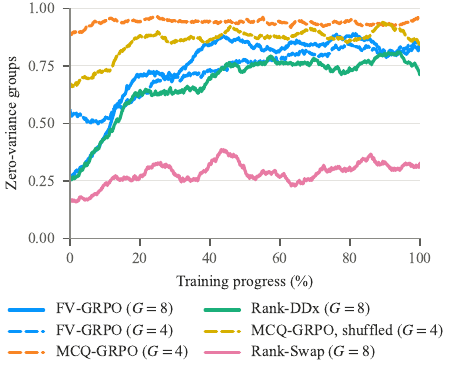}
\caption{Fraction of rollout groups with zero reward variance over training
(moving average over 8\% of each run). Color denotes the method and line style the rollout group size.
For the ranking runs, a group counts only if all three rank columns have zero
variance. Rank-Swap stays low because it rewrites groups whose rank-1 column
has no variance (Section~\ref{sec:ranking}).}
\label{fig:dynamics}
\end{figure}

\paragraph{Why RL stops near 40\%.}
FV-GRPO improves top-1 substantially, but every full-vocabulary RL variant in Table~\ref{tab:main_results}, including both ranking variants, ends between 38.8\% and 40.0\%. Training dynamics point to exploration rather than reward design as the bottleneck (Figure~\ref{fig:dynamics}). In Rank-DDx, policy entropy fell from 0.26 to 0.05, and when the gold entity appeared only at rank~2 or~3, all eight rollouts usually agreed on the same rank-1 entity, which leaves no signal to promote the gold. Entities that the Stage~1 model never produces cannot be discovered by on-policy RL. Improving the Stage~1 initialization, or adding exploration that reaches rare entities, is therefore the more promising lever than reshaping the reward further.

\section{Conclusion}

Standard MCQ evaluation obfuscates large generalization failures in medical VLMs, as demonstrated by a model that achieves 96.30\% accuracy on standard MCQs, maintains 95.54\% accuracy when evaluated without the image, and yet plummets to 6.68\% when required to name the finding from the full vocabulary. 
A two-stage approach of full-vocabulary SFT followed by GRPO raises full-vocabulary accuracy to 40.01\%, where zero-shot medical VLMs stay below an image-independent canonical output. %
Importantly, this model demonstrates reliance on visual context and strongly reduces permutation sensitivity to option order.
A rank-level variant produces ranked differentials whose top-3 recall clearly exceeds an image-independent canonical output list. Evaluations of medical VLMs should therefore go beyond multiple choice and compare every result against image-independent baselines.

\section*{Limitations}
\label{sec:limitations}

\textbf{Bounded vocabulary.} The model chooses from 26 knee or 44 brain entities that are shown in the prompt. This is classification over a larger label set, not open-world diagnosis or report generation. \textbf{2D slices.} Inputs are single slices, whereas clinical reading integrates volumetric series and multiple sequences.
\textbf{Splits.} Splits are volume-disjoint, but fastMRI provides no patient identifiers, so a patient could contribute volumes to both splits.
\textbf{Gold labels.} We use the questions, answer keys, and splits of the benchmark as released. The gold entity of a full-vocabulary query is the correct option of a single MCQ, so other findings that fastMRI+ annotates on the same slice are not counted as correct.
\textbf{Single runs.} Each configuration was trained once, so the results do not reflect seed variance.
\textbf{Class imbalance.} Prediction mass concentrates on frequent entities, especially on knee, and rare entities are rarely or never predicted. We report per-class results but do not solve this.
\textbf{Reward and judge.} We validated the deterministic resolver on our output format only and did not compare it with an LLM judge or with human review of the reasoning text, whose clinical correctness is not evaluated. 
\textbf{Ablations.} Rank-Swap was not compared with a variant that writes the same reasoning paragraph but does not swap. Top-3 recall for models not trained to rank depends on the prompt used to elicit a list. We fixed one common prompt in advance and checked a second one for FV-GRPO only.
\textbf{Single backbone.} All trained models use Qwen3-VL 8B. Other model families are evaluated only zero-shot, so the training results may not transfer to other families or sizes.

\section*{Ethics Statement}
The models presented are research prototypes and are not approved for autonomous clinical deployment or triage. Automated medical AI carries clinical risk, since false negatives may delay interventions, and false positives may prompt unnecessary or invasive procedures. The per-anatomy results show that the models favor frequent findings and miss rare ones, which would be particularly harmful in clinical use. Any such system must operate within a human-in-the-loop workflow that assists certified radiologists. All experiments use de-identified, publicly released fastMRI and fastMRI+ data under their data-use agreements.

\bibliography{custom}

\appendix

\section{Prompt Templates}
\label{app:prompts}

All prompt formats share a clinical system prompt that sets the radiologist persona,
restricts the evidence to the provided slice, and fixes the output format. We show an
abridged version below. The full prompt additionally names a musculoskeletal radiologist (knee) or a
neuroradiologist (brain), states the image size, and requests a
\texttt{``bboxes''} key for bounding boxes, which we do not use in this work.
\begin{quote}\small\ttfamily
System Base: You are an expert radiologist interpreting MRI scans. Answer each
question based only on the provided image. Respond with a single JSON object
with keys: "reasoning" (clinical analysis) and "answer" (final prediction).
\end{quote}

\paragraph{Closed-world (MCQ) prompt.}
\begin{quote}\small\ttfamily
System: <System Base>\\
User: [Image] Question: What type of injury is present? (A) Meniscus Tear (B)
Ligament Tear (C) Fracture (D) Normal. Respond with the letter only in the
"answer" field, e.g. (A). Respond ONLY with the JSON object, no other text.\\
Assistant: \{"reasoning": "<justification>", "answer": "(A)"\}
\end{quote}

\paragraph{Full-vocabulary prompt.}
The candidate options are removed from the user turn, and the vocabulary $\mathcal{D}$ is appended
to the system prompt.
\begin{quote}\small\ttfamily
System: <System Base> Choose your answer from this list only: [Pathology\_1,
\dots, Pathology\_N]\\
User: [Image] Question: What type of injury is present? Respond with one
disease name from the list, written exactly as it appears there, in the
"answer" field. Respond ONLY with the JSON object, no other text.\\
Assistant: \{"reasoning": "<justification>", "answer": "<pathology name>"\}
\end{quote}

\paragraph{Rank-DDx prompt.}
The system prompt and the vocabulary are the same as in the full-vocabulary prompt, except that the list is introduced by
``Choose your diagnoses from this list only:''. The user turn ends with the
instruction below, followed by a format line that restricts the reply to the
numbered list.
\begin{quote}\small\ttfamily
List your top 3 most likely differential diagnoses in descending order of
likelihood, choosing strictly from the provided list.\\
Assistant: 1. <Diagnosis 1>\textbackslash n2. <Diagnosis 2>\textbackslash n3. <Diagnosis 3>
\end{quote}

\paragraph{Rank-Swap prompt.}
\begin{quote}\small\ttfamily
First, provide a brief clinical reasoning of the visual findings (1-2
sentences), noting key parenchymal, joint, or bone characteristics. Then, list
your top 3 most likely differential diagnoses in descending order of
likelihood, choosing strictly from the provided list.\\
Assistant: Reasoning: <text>\textbackslash n1. <Diagnosis 1>\textbackslash n2. <Diagnosis 2>\textbackslash n3. <Diagnosis 3>
\end{quote}
We also use this prompt as the common protocol to obtain the top-3 entries of all models
that were not trained to rank (Base, the zero-shot medical VLMs, MCQ-SFT, both MCQ-GRPO
models, FV-SFT, and FV-GRPO) in
Table~\ref{tab:main_results}, always with the fixed dictionary order used in
training.

\section{Hyperparameters and Training Configuration}
\label{app:hparams}

All models use Qwen3-VL 8B. Every adapter is a LoRA with rank $r=16$,
$\alpha=16$, and no dropout on the attention and feed-forward projections of
the language model, and the vision encoder is kept frozen. All runs use seed 3407 and
a single A100 GPU (40 or 80 GB).

\paragraph{Supervised fine-tuning (MCQ-SFT and FV-SFT).}
Two epochs (1{,}236 optimizer steps), effective batch size 8 (per-device batch
2, gradient accumulation 4), peak learning rate $1\times10^{-4}$ with a 3\%
warmup and cosine decay, 8-bit AdamW, weight decay 0.01, and maximum sequence
length 2{,}048.

\paragraph{FV-GRPO and MCQ-GRPO.}
One epoch, learning rate $5\times10^{-6}$ with cosine decay and warmup ratio
0.1, weight decay 0.1, gradient clipping at 0.1, and an effective batch of 16
completions (per-device batch 4, gradient accumulation 4). Rollouts use
temperature 1.0 and top-$p$ 1.0, with maximum prompt length 1{,}024 and maximum
completion length 320 tokens. As in Dr.~GRPO \citep{liu2025drgrpo}, the summed
token loss is divided by the maximum completion length rather than by each
completion's length. Unlike Dr.~GRPO, we keep the standard-deviation scaling
of the advantage. We use clipping $\epsilon=0.2$, sequence-level importance
sampling, and KL coefficient $\beta=10^{-3}$. In all RL runs, each batch of
rollouts is used for a single policy update, so every importance ratio equals
one when it is evaluated and clipping never activates (the logged clipped
fraction is zero throughout training). FV-GRPO uses
$G\in\{4,8\}$ (1{,}234 and 2{,}468 steps) and is initialized from FV-SFT.
MCQ-GRPO uses $G=4$ (1{,}235 steps), is initialized from MCQ-SFT, and receives
the reward of the original MCQ letter task. The shuffled variant is trained on
a copy of the training split in which the options of every question are
randomly permuted and the answer letters are remapped accordingly, so that
the correct answer is no longer concentrated on (A).

\paragraph{Rank-DDx and Rank-Swap.}
Both variants are initialized from FV-SFT and trained for one epoch (2{,}469
optimizer steps) with $G=8$, learning rate $5\times10^{-6}$ with cosine decay
and warmup ratio 0.1, weight decay 0.1, gradient clipping at 0.1, effective
batch size 16 (4 $\times$ 4 accumulation), asymmetric clipping
\citep{yu2025dapo} with
$\epsilon_{\text{low}}=0.06$ and $\epsilon_{\text{high}}=0.08$, KL coefficient
$\beta=10^{-3}$, item-level importance ratios, a token-level loss normalized
by the number of completion tokens in the batch \citep{yu2025dapo}, group-wise
reward scaling, and maximum completion length 128 (Rank-DDx) or 256 (Rank-Swap)
tokens. Rank-Swap swaps at most one
rollout per group, promoting a gold entity from rank~2 or~3. Both use the
fixed dictionary order of Appendix~\ref{app:vocab}. One run takes about
6~hours (Rank-DDx) or 14~hours (Rank-Swap) on one A100 80GB GPU.

\section{Canonical Pathology Vocabulary}
\label{app:vocab}

The vocabulary $\mathcal{D}$ consolidates the answer options of the benchmark into 26 knee
and 44 brain entities. Only entities that are a gold answer for at least one
question of the training split are kept. The test split is not used for this selection. An
earlier knee list with 56 entities also contained 30 entities that are never a gold answer. In a
pilot run, these entities absorbed a sizeable share of the model's answers while being unable
to earn reward, so they were removed. The mapping of knee strings to canonical
entities was curated manually on the training split. Spelling variants,
synonyms, and location-qualified variants of the same finding are mapped to
the most frequent training spelling, whereas graded and generic findings are
kept separate (e.g., \emph{ACL Sprain} vs.\ \emph{ACL High Grade Sprain}, and
\emph{Cartilage Defect} vs.\ \emph{Cartilage - Partial Thickness loss/defect}),
as are location-specific findings (e.g., \emph{Subchondral Edema} vs.\ \emph{Bone Edema}). Brain
options need no mapping, since their 46 distinct training strings contain no
variants of one another. In contrast, the 172 knee strings reduce to 126 by case
normalization alone. The
order in which $\mathcal{D}$ is listed in the prompt is fixed and not alphabetical, and every entity with at
least 100 training gold occurrences is kept out of the first and last five
positions, because long lists are read with a bias toward their ends. The
entities are listed below in alphabetical order.

\paragraph{Knee (26).}
{\small ACL High Grade Sprain, ACL Low-Grade Sprain, ACL Sprain, Bone
Contusion, Bone Lesion, Cartilage - Full Thickness loss/defect, Cartilage -
Partial Thickness loss/defect, Cartilage Defect, Displaced Meniscal Tissue,
Joint Bodies, Joint Effusion, LCL Complex - Low-Mod Grade Sprain, Ligament
Sprain, Ligament Tear, Low-Mod Grade Sprain, MCL Low-Mod Grade Sprain, MCL
Sprain, Meniscus Tear, Muscle Strain, No injury, Osteochondral lesion, PCL
Low-Mod Grade Sprain, PCL Sprain, Periarticular Cyst, Soft Tissue Lesion,
Subchondral Edema.}

\paragraph{Brain (44).}
{\small Acute disseminated encephalomyelitis (ADEM), Amyotrophic lateral
sclerosis (ALS), Autoimmune encephalitis, Brain abscess, Central pontine
myelinolysis, Cerebral venous sinus thrombosis, CNS lymphoma, CNS tuberculoma,
Craniectomy, Craniectomy with Cranioplasty, Craniotomy, Dural thickening,
Edema, Encephalomalacia, Enlarged ventricles, Epidermoid cyst, Extra-axial
mass, Glioblastoma multiforme, Hemorrhage, Infarct, Intracranial hemorrhage,
Intraventricular substance, Lacunar infarct, Likely cysts, Mass, Meningioma,
Neurocysticercosis, Neurosyphilis, None, Nonspecific lesion, Nonspecific white
matter lesion, Normal variant, Paranasal sinus opacification, Pilocytic
astrocytoma, Possible artifact, Posterior reversible encephalopathy syndrome
(PRES), Posttreatment change, Resection cavity, Stroke, Subdural hematoma,
Tuberous sclerosis, Tumor, Wernicke encephalopathy, Wilson disease.}

\section{Resolver Audit}
\label{app:audit}

The resolver, which maps the model output to entities of $\mathcal{D}$, reads only the JSON \texttt{answer} field and never parses the reasoning text, so negations or hedges inside the rationale cannot change the
reward. Over the 1{,}482 scored test queries, none of the FV-SFT, FV-GRPO
($G=8$), Rank-DDx, or Rank-Swap outputs failed JSON parsing. Every
predicted entity string matched an entry of $\mathcal{D}$ verbatim,
and multi-entity answers were comma-separated lists of verbatim entries. The
mapping of knee strings was therefore never needed to resolve predictions. It
is used only for the gold answers, where it recovers the gold entity for 27
knee test queries (3.6\%) and 105 knee training questions (4.2\%). We prefer
this deterministic resolver to an LLM judge \citep{zheng2023judging} because
the reward is queried for tens of thousands of rollouts during training, where
judge latency and drift are costly and a learned reward would be harder to
audit. The audit validates the resolver for our constrained output format
only. Free-text reports would instead require negation detection and LLM-based judging
\citep{peng2018negbio,ostmeier2024green}.

\section{Ranking Reward Details}
\label{app:ranking}

\paragraph{Binary vs.\ cumulative reward.}
A DCG-style return $r_k = \sum_{j \ge k} h_j / \log_2(j+1)$, where $h_j$ is
the hit indicator at rank $j$, lets rank $k$ inherit the hits of all lower
ranks. For a gold set \{\emph{Cartilage - Partial Thickness loss/defect},
\emph{Meniscus Tear}\} and the rollout ``1.~No injury, 2.~Meniscus Tear,
3.~Cartilage Defect'', the hits are $[0,1,0]$. The DCG return at rank~1 is
$1/\log_2 3 \approx 0.63$, whereas the binary return at rank~1 is $0$. Within a
group, DCG can therefore assign a positive rank-1 advantage to a list that
opens with a wrong entity whenever a correct one follows, which works against
the top-1 objective. The binary reward does not have this property.
Because rewards are standardized separately for each rank across the group,
multiplying the reward of rank~$k$ by a fixed positive weight (e.g.,
$1.0/0.4/0.1$ for ranks~1--3) leaves the advantages unchanged apart from the
small constant $\epsilon_{\mathrm{std}}$, so we use unweighted binary hits.

\paragraph{Rank swap.}
For each group of $G$ rollouts we check whether any rollout has a gold entity
at rank~1. If none does and at least one completed rollout has a gold entity at
rank~2 or~3, the one with the best-ranked gold is copied with that line moved
to rank~1 and the other lines shifted down. The reasoning prefix is kept byte
for byte. The copy replaces a completed rollout of the same group that earned
nothing at any rank, or its own source if no such rollout exists, before
rewards and advantages are computed. Truncated rollouts are never used, so an
incomplete list is never rewritten into a complete one. The copy's reasoning
tokens are masked from the loss. Groups with a gold at rank~1 or with no gold
anywhere are left unchanged.

\section{Training Dynamics}
\label{app:dynamics}

\begin{table}[!htbp]
\centering
\small
\begin{tabular}{lccc}
\toprule
\textbf{Run} & \textbf{First} & \textbf{Last} & \textbf{All} \\
\midrule
\multicolumn{4}{l}{\emph{Fraction of zero-variance groups}} \\
MCQ-GRPO ($G=4$) & 0.93 & 0.94 & 0.94 \\
MCQ-GRPO, shuf.\ ($G=4$) & 0.76 & 0.89 & 0.86 \\
FV-GRPO ($G=4$) & 0.55 & 0.82 & 0.73 \\
FV-GRPO ($G=8$) & 0.34 & 0.80 & 0.75 \\
Rank-DDx ($G=8$) & 0.34 & 0.78 & 0.67 \\
Rank-Swap ($G=8$) & 0.18 & 0.30 & 0.28 \\
\midrule
\multicolumn{4}{l}{\emph{Policy entropy}} \\
Rank-DDx & 0.26 & 0.05 & 0.09 \\
Rank-Swap$^{\ast}$ & 0.21 & 0.30 & 0.24 \\
\bottomrule
\end{tabular}
\caption{Training dynamics computed from the per-step training logs of the
reported runs, averaged over the first 250, the last 250, and all steps. Entropy is logged only for the ranking runs. $^{\ast}$Includes
reasoning tokens, so not directly comparable with Rank-DDx.}
\label{tab:dynamics}
\end{table}

During Rank-Swap training, 20.3\% of the rollout groups contained a gold
entity at rank~2 or~3 in some rollout but at rank~1 in none. In these groups
the rank-1 column carries no learning signal, and they are the groups that
rank swapping repairs.

\section{Black-Image Control}
\label{app:blank}

To test whether a model uses the image, we replace every test image with a
black square of the same size and keep the
question, the options, the prompt, and the scorer unchanged. A black image carries no
visual information, so a model that relies on the image should fall to chance
level, which is 25\% for a random choice among four MCQ options, and about 3\% for a random entity from the dictionary in the full-vocabulary task. Even a model that ignores the image and always gives the most frequent answer already
reaches 88.70\% on MCQs by always answering (A), and 25.03\% on  
full-vocabulary top-1. A black-image accuracy far above chance therefore shows
that a model answers without fully understanding the image.
Table~\ref{tab:blank} reports MCQ accuracy on the original option order and
full-vocabulary top-1 accuracy. Each model is evaluated with a black image on
the task it was trained for, and Base, MCQ-SFT, and FV-GRPO ($G=8$) are also
evaluated on the other task as a cross-check. With a
black image, every full-vocabulary model answers almost every query of an
anatomy with the same entity (e.g., \emph{No injury} and \emph{None} for
FV-GRPO, $G=8$), so its black-image accuracy reflects which entity it falls
back to rather than any visual evidence.

\begin{table}[!htbp]
\centering
\small
\setlength{\tabcolsep}{3pt}
\begin{tabular}{lcccc}
\toprule
& \multicolumn{2}{c}{\textbf{MCQ (Orig.)}} & \multicolumn{2}{c}{\textbf{FV top-1}} \\
\cmidrule(lr){2-3}\cmidrule(lr){4-5}
\textbf{Model} & \textbf{Image} & \textbf{Black} & \textbf{Image} & \textbf{Black} \\
\midrule
Image-indep.\ output & 88.70 & 88.70 & 25.03 & 25.03 \\
\midrule
Base (zero-shot) & 43.58 & \phantom{0}7.32 & \phantom{0}8.16 & \phantom{0}5.13 \\
MCQ-SFT & 96.30 & 95.54 & \phantom{0}6.68 & \phantom{0}3.04 \\
MCQ-GRPO & 96.44 & 92.26 & \phantom{0}6.82 & -- \\
MCQ-GRPO, shuffled & 88.98 & 84.38 & 21.32 & -- \\
\midrule
FV-SFT & 50.14 & -- & 30.23 & \phantom{0}8.91 \\
FV-GRPO ($G{=}4$) & 53.00 & -- & 39.27 & 19.70 \\
FV-GRPO ($G{=}8$) & 54.11 & 32.01 & 40.01 & \phantom{0}5.20 \\
Rank-DDx & 55.23 & -- & 38.80 & \phantom{0}8.91 \\
Rank-Swap & 56.62 & -- & 39.34 & 19.84 \\
\bottomrule
\end{tabular}
\caption{Accuracy (\%) with the real image and with a black image. MCQ uses
the 1{,}434 single-answer questions in their original order, and FV top-1 uses
the 1{,}482 scored queries. A dash (--) marks a setting that was not evaluated.}
\label{tab:blank}
\end{table}

\section{Per-Class Results}
\label{app:perclass}

Table~\ref{tab:macro} reports class-balanced (macro-averaged) recall over the
entities present in the test split, and Tables~\ref{tab:perclass_knee}
and~\ref{tab:perclass_brain} give per-class recall for selected models. Only
the 1{,}418 queries with a single gold entity are included, so that each query
belongs to exactly one class. Many classes are small (15 of the 26 brain
classes have fewer than ten test queries), so macro-averaged values are noisy.

\begin{table}[!htbp]
\centering
\small
\setlength{\tabcolsep}{3.5pt}
\begin{tabular}{lcccc}
\toprule
& \multicolumn{2}{c}{\textbf{Knee (16)}} & \multicolumn{2}{c}{\textbf{Brain (26)}} \\
\cmidrule(lr){2-3}\cmidrule(lr){4-5}
\textbf{Model} & \textbf{Top-1} & \textbf{Top-3} & \textbf{Top-1} & \textbf{Top-3} \\
\midrule
Image-indep.\ output & \phantom{0}6.3 & 18.8 & \phantom{0}3.8 & 11.5 \\
\midrule
Base (zero-shot) & \phantom{0}8.8 & 17.8 & \phantom{0}3.9 & 16.1 \\
MCQ-SFT & \phantom{0}7.0 & 16.6 & \phantom{0}6.1 & 11.5 \\
MCQ-GRPO & \phantom{0}9.9 & 19.1 & \phantom{0}5.5 & 14.9 \\
MCQ-GRPO, shuffled & \phantom{0}6.1 & 18.3 & \phantom{0}4.8 & 16.1 \\
FV-SFT & 15.1 & 26.0 & 11.4 & 16.9 \\
FV-GRPO ($G{=}4$) & 15.9 & 24.8 & 12.2 & 17.4 \\
FV-GRPO ($G{=}8$) & 16.3 & 23.9 & 12.9 & 22.0 \\
Rank-DDx & \textbf{17.5} & \textbf{34.9} & \textbf{13.1} & 23.4 \\
Rank-Swap & 16.4 & 30.1 & 11.8 & \textbf{23.8} \\
\bottomrule
\end{tabular}
\caption{Macro-averaged recall (\%) over the test classes. Top-1 uses the
full-vocabulary prompt, and top-3 uses the ranked lists of
Table~\ref{tab:main_results}.}
\label{tab:macro}
\end{table}

\begin{table}[!htbp]
\centering
\scriptsize
\setlength{\tabcolsep}{2.5pt}
\begin{tabular}{lrcccc}
\toprule
\textbf{Entity} & \textbf{$n$} & \textbf{SFT} & \textbf{GRPO} & \textbf{DDx} & \textbf{DDx@3} \\
\midrule
Meniscus Tear & 254 & 45 & 98 & 95 & 100 \\
Cartilage - Partial Thickness & 93 & 51 & 0 & 1 & 98 \\
Joint Effusion & 67 & 66 & 91 & 96 & 96 \\
Cartilage Defect & 54 & 0 & 0 & 0 & 0 \\
ACL Low-Grade Sprain & 41 & 0 & 0 & 0 & 78 \\
Subchondral Edema & 41 & 5 & 0 & 0 & 46 \\
Periarticular Cyst & 40 & 70 & 65 & 78 & 65 \\
Bone Contusion & 38 & 0 & 0 & 0 & 0 \\
No injury & 38 & 5 & 8 & 11 & 71 \\
ACL High Grade Sprain & 32 & 0 & 0 & 0 & 0 \\
Soft Tissue Lesion & 20 & 0 & 0 & 0 & 5 \\
Ligament Sprain & 7 & 0 & 0 & 0 & 0 \\
MCL Low-Mod Grade Sprain & 7 & 0 & 0 & 0 & 0 \\
Cartilage - Full Thickness & 2 & 0 & 0 & 0 & 0 \\
Low-Mod Grade Sprain & 2 & 0 & 0 & 0 & 0 \\
PCL Sprain & 1 & 0 & 0 & 0 & 0 \\
\bottomrule
\end{tabular}
\caption{Per-class recall (\%) on knee. The columns give FV-SFT (SFT), FV-GRPO with $G=8$ (GRPO),
Rank-DDx top-1 (DDx), and the top-3 recall of the Rank-DDx list (DDx@3). In the cartilage
entries, the suffix ``loss/defect'' is omitted.}
\label{tab:perclass_knee}
\end{table}

\begin{table}[!htbp]
\centering
\scriptsize
\setlength{\tabcolsep}{2.5pt}
\begin{tabular}{lrcccc}
\toprule
\textbf{Entity} & \textbf{$n$} & \textbf{SFT} & \textbf{GRPO} & \textbf{DDx} & \textbf{DDx@3} \\
\midrule
Craniotomy & 117 & 38 & 89 & 50 & 90 \\
Nonspecific white matter lesion & 92 & 77 & 78 & 83 & 87 \\
Nonspecific lesion & 85 & 35 & 7 & 32 & 72 \\
Mass & 66 & 38 & 50 & 35 & 45 \\
Posttreatment change & 64 & 0 & 0 & 0 & 81 \\
Edema & 54 & 7 & 4 & 4 & 24 \\
Enlarged ventricles & 47 & 47 & 62 & 72 & 55 \\
None & 38 & 0 & 0 & 0 & 53 \\
Encephalomalacia & 37 & 0 & 0 & 0 & 0 \\
Resection cavity & 20 & 55 & 45 & 55 & 65 \\
Lacunar infarct & 14 & 0 & 0 & 0 & 36 \\
Dural thickening & 9 & 0 & 0 & 11 & 0 \\
Extra-axial mass & 9 & 0 & 0 & 0 & 0 \\
Craniectomy with Cranioplasty & 6 & 0 & 0 & 0 & 0 \\
Normal variant & 6 & 0 & 0 & 0 & 0 \\
Possible artifact & 5 & 0 & 0 & 0 & 0 \\
Ten further classes ($n \le 2$ each) & 12 & 0 & 0 & 0 & 0 \\
\bottomrule
\end{tabular}
\caption{Per-class recall (\%) on brain, columns as in
Table~\ref{tab:perclass_knee}. The ten classes with at most two test queries
(Neurosyphilis, Stroke, Autoimmune encephalitis, CNS tuberculoma, Central
pontine myelinolysis, Epidermoid cyst, Hemorrhage, Neurocysticercosis, Tumor,
Wilson disease) are pooled, and none of them is recovered in any column.}
\label{tab:perclass_brain}
\end{table}

\end{document}